# Can We Remember What We Have Only Inferred? Language, Memory, and Conversational AI

**Ran Pei**

**Tianjin Chengjian University**

**Edward Ruoyang Shi**

**Tianjin University of Finance and Economics Pearl River College**

**Email:edwardshiruoyangend@gmail.com**

**Abstract**

In October a student writes, “I lost the election again.” A friend who knows the student ran only once before, in May, can infer the earlier result. Can the friend remember a fact learned in this way? We argue that a retained inference can support a claim to remember the outcome. Remembering that the student reported it in May requires evidence of a particular exchange. English and Mandarin examples show how the scope of repetition distinguishes a recurring event from a repeated report. We then analyze 96 constructed dialogue histories to determine which distinctions survive when an assistant compresses a conversation. In the 64 histories where the October message supports both outcomes, a record of outcomes alone permits at most 50% accuracy on a balanced question about personal disclosure in May. Preserving the first and last supporting entries raises this ceiling to 75%. An intervening disclosure can vary while both entries remain identical. In the 32 controls, the October message concerns only the current outcome and the same policy preserves every disclosure distinction. The same limits hold whether the October message presupposes or explicitly states the earlier outcome. We outline a separate behavioral test of whether wording affects source judgments when the full dialogue is available.

**Keywords** presupposition, inference, source monitoring, dialogue memory, conversational AI

## 1 Introduction

A friend runs for class representative in May and again in October. You know these are the only two elections she has ever contested. In May, after the vote, the two of you discuss her campaign speech at length. She says nothing about the result. In October, when the votes are in, her entire message reads *I lost again*. By December, as she considers running a third time, you might say either of the following.

(1) a. *I remember that you lost in May.*
    b. *I remember you telling me in May that you lost.*

Your friend can accept (1a) and object to (1b) without disputing either election result. In (1a), *in May* locates the loss. In (1b), it locates an act of telling. Both the May conversation and the May defeat are real. What your friend contests is the claim that the two of you discussed the defeat on that occasion.

What, then, might you remember in December? Suppose you worked out in October that your friend had lost in May and retained that conclusion. You could remember the result even if you had forgotten the wording of her message. Suppose instead that you remember the October message word for word and work out the May result only when she raises the prospect of a third election. Either way, you can answer the question *How did she do in May?* We argue that the first case counts as remembering an inferred fact. In the second, what you remember is the message from which you can reconstruct that fact. Neither history warrants (1b).

How can we tell whether an inference has survived in memory? In a cued recall task, Brewer (1977) found that participants sometimes reproduced what a sentence pragmatically implied in place of what it said. Evidence that an inference can persist comes from a different kind of task. Klin et al. (1999) found that readers slowed down when a sentence contradicted an earlier prediction, even after an unrelated episode intervened. As Noordman and Vonk (2015, p. 38) point out, a later recall response alone generally leaves open whether the reader drew the inference during comprehension or at retrieval. The example in (1) raises a further question. Even if a conclusion was drawn and retained, what entitles a listener to attribute it to a particular exchange?

The contribution of *again* helps us specify the problem. On its repetitive reading, *again* presupposes a previous event of the relevant kind. An addressee who finds no suitable antecedent can sometimes supply the missing background through *presupposition accommodation* (van der Sandt, 1992; von Fintel, 2008). Identifying the earlier defeat as the May defeat takes a further step. Had the student also run in March, the October message alone would have left the date open. Establishing that she disclosed the result in May requires evidence of a different event altogether.

Experiments on *again* and *continue* examine how comprehenders respond when the context fails to support a presupposition (Bacovcin et al., 2018). Other work asks how readily readers recover information conveyed by different triggers (Masia et al., 2023). Our question brings this literature into contact with *source monitoring*, the processes by which people judge where mental contents came from (Johnson et al., 1993). In conversation, such judgments inform what speakers take themselves to share with particular partners (Brown-Schmidt and Duff, 2016). What two partners now take for granted may have entered their conversation only moments ago.

A conversational assistant offers a way to hold the speaker and the October message fixed while altering the earlier exchange. Suppose the student ends the May conversation with the words *I lost*. A summary of the two election results is equally accurate in the original and revised histories. Yet the answer to *Did I tell you in May that I lost?* must change. One might try to repair the summary by attaching to each fact the first piece of evidence for it. Now suppose a shared notice had already announced the result before the student wrote in May. Her subsequent report can come and go without changing that first piece of evidence. Even the last piece of evidence remains fixed if she refers to the earlier loss again in October.

This observation suggests a computational question with an exact answer. Given a specified record, which questions about the dialogue can any reader of that record reliably resolve? We show that a later utterance can add evidence for an event while making an earlier act of telling unrecoverable under a policy that keeps the first and last supporting entries. The additional evidence matters because it changes which entries survive compression.

Section 2 identifies the event contributed by the repetition marker. Section 3 separates remembering an inference from reconstructing it and assigning it a source. Sections 4 and 5 derive and check the limits of several dialogue records. Section 6 turns the distinctions into tests for conversational systems and human memory. Section 7 returns to the question of what the friend can claim to remember.

# 2 Which event happened before?

## 2.1 A previous defeat and a previous report

The scope of a repetition marker determines what the speaker presents as having happened before. Compare (2a) and (2b) in a conversation between the same two people. In (2b), take the message and its addressee to be fixed across occasions.

(2) a. *I lost the election again.*
    b. *I am telling you again that I lost the election.*

A student who has lost twice and never mentioned the first loss can sincerely produce (2a). A student who has lost just once and is repeating the news can sincerely produce (2b). This contrast concerns the scope of the repetitive operator over two different predicates. It is independent of the familiar choice between a repeated action and a restored result state in the analysis of *again*-type expressions (von Stechow, 1996).

For the intended readings, let $P$ be a contextually restricted event predicate, $e$ the current event and $e' \prec e$ temporal precedence. A schematic description suffices.

$$
\begin{aligned}
\text{Current event} &\qquad P(e), \\
\text{Presupposed earlier event} &\qquad \exists e' \left[ P\left(e'\right) \land e' \prec e \right].
\end{aligned}
\tag{2.1}
$$

In (2a), $P$ is losing a relevant election. In (2b), $P$ is telling this addressee that the speaker lost the election. The description abstracts away from tense and the internal structure of the event predicate. Its purpose is to identify which relation recurs. Even in (2b), an earlier telling need not have been in May.

The contrast survives a change of language. Consider the Mandarin examples in (3), with *yòu* interpreted repetitively. The translations give the readings under discussion.

(3) a. *Wǒ yòu luòxuǎn le.* I lost the election again.’
    b. *Wǒ yòu tíqǐ le nà cì luòxuǎn.* I mentioned that defeat again.’

In (3b), the same loss can figure in several conversations. The object of *tíqǐ* ‘mention’ identifies the defeat, while the act of mentioning repeats. The sentence leaves the audience of the earlier mention open, a further reason to resist assigning it to a particular interlocutor. Liu and Yip (2026) show that the interpretation of Chinese repetition markers is sensitive to the size of the structures across which they take scope. The simple clauses in (3) illustrate a local contrast. They provide no evidence of equivalent processing costs in English and Mandarin.

There is a useful test for what an interlocutor might challenge. After (2a) the speaker can add *I never told you about the first loss*. After (2b), the continuation *I have never told you that before* calls for a repair on the stipulated reading. A listener may object to either speaker’s assumptions, but only the second continuation directly challenges the repetition of a speech act.

## 2.2 What the context supplies

Let $m$ and $o$ be the May and October elections, $L(x)$ the proposition that the student lost election $x$, and $C$ the inventory of relevant elections known to the interlocutors. In the opening dialogue the current election is $o$. Let $B$ be the background requirement conveyed by (2a). Then

$$
B = \exists x \in C \, [x \prec o \land L(x)], \quad B \land (\{x \in C : x \prec o\} = \{m\}) \Rightarrow L(m). \tag{2.2}
$$

If a March election is added, $B$ is compatible with a loss in March and a win in May. A different inventory can thus leave the presupposition satisfied while blocking the inference to May.

Neither premise of (2.2) mentions a conversation. The listener might have learned the result by attending the count, reading a notice, or hearing the speaker announce it. In the absence of prior evidence the October message itself can supply the background. Analyses differ over the relation between resolving an anaphoric dependency and adjusting the conversational context (van der Sandt, 1992; von Fintel, 2008). The present argument requires only that accommodation sometimes succeeds. A listener who questions the identification by asking *When did you lose before?* has located exactly the point at which more evidence is needed.

The phrase *only inferred* in the title thus has a restricted sense. The speaker supplies the existence of a previous loss through the conventional contribution of *again*. The listener infers its identity from that contribution and the event inventory. The inference can be warranted even when the speaker never uttered the proposition *I lost in May*. Treating the whole interpretation as a guess would obscure this division of labor.

### 2.3 What counts as telling?

There is a reasonable objection to (1). If the speaker intentionally conveyed the earlier result in October, a friend might truthfully say in December, *You told me you had lost before*. Indirect speech permits considerable freedom in conveying a message. Even *You told me about May* could be defensible if the relevant events were clear. Our argument allows this use. The restrictive phrase in (1b) is *in May*. Moving the time of the reported event onto the act of telling changes which encounter the speaker is claiming to remember.

For that reason the test below asks whether the student *personally stated the outcome in the May message*. The critical messages either make an unambiguous report or say something compatible with both outcomes. They avoid cases in which conversational uptake settles an open question. If the assistant asks *Did you lose?* and the student replies *Yes*, the student can publicly confirm the result without repeating its lexical content. If the assistant asks the same question and receives no answer, the question alone has a different status (Farkas and Bruce, 2010). A rule based on finding *lost* in the student’s reply would miss the confirmation. The restricted question gives the constructed cases determinate answers while leaving these richer forms of acknowledgment for a separate analysis.

## 3 What does the listener remember?

### 3.1 A fact, a message and an encounter

The student experienced the election. Her friend may never have entered the room where the votes were counted. What the friend experienced was receiving a message in October. She could recall looking at her phone on the bus, feel certain that she inferred the May defeat, and be unable to remember the student’s exact words. Alternatively, she could remember the precise wording because it struck her as unusually terse, with no recollection of having considered the earlier result.

The distinction between an event representation and recollection of an episode in one’s own past is important here. In discussing the relation between linguistic structure and episodic memory, Shi (2024, pp. 12–13) distinguishes representing an event from consciously reliving it. In our example the same act of comprehension can involve two events with different relations to the listener. The listener represents a defeat experienced by someone else and participates in the exchange through which she learns of it. A representation of the defeat may include the candidate, the office and the date. None of those details locates the act of learning about it. The distinction remains even if both events have rich temporal and spatial detail.

We use *remembering that $p$* in an ordinary propositional sense. A sufficient case for present purposes is one in which the listener reached the warranted conclusion $p$ earlier, retained information specific to that conclusion, and draws on it in answering now. This makes room for forgetting how the conclusion was reached. It also permits a listener to check a remembered conclusion against the premises again. We leave open whether every ordinary use of *remember* requires retention in this sense. A more permissive account might count reconstructing $p$ entirely from retained premises as remembering $p$. The two histories would still differ over when the inference was made, and neither would turn an unreported result into a May disclosure.

## 3.2 Why an accurate answer is ambiguous

Consider two questions put to the friend in December. One asks whether the student lost in May. The other asks which words the student used in May to report her loss. A listener could correctly answer the first and reject the premise of the second. She could also give a correct first answer and mistakenly quote the October message as evidence for a May conversation. Confidence about the outcome would do little to adjudicate between those sources.

The possibility of such a dissociation has several empirical precedents. Chan and McDermott (2006) asked listeners to choose between presented and pragmatically inferred wording and to classify their experience of recognition. Inferred alternatives could elicit judgments of remembering. Kou and Hohenstein (2024) examined how the perceived likelihood of fulfilling an intention affects memory for outcomes described in text. In both cases it matters what the listener takes to have happened. Our example holds the earlier outcome fixed and asks whether it featured in a particular exchange. An error can be entirely about the conversation even when the listener’s account of the world is correct.

A similar distinction arises in dialogue research. Brown-Schmidt et al. (2025) assessed what members of a group recalled from conversation and how accurately they attributed recalled material to speakers. In the election case the only conversational partner is the student. Fixing the speaker removes one source of uncertainty while leaving open the occasion of the report. A person who remembers the words *I lost* and the sound of this friend’s voice may have good evidence about who spoke and little evidence about which encounter supplied the words. Source judgments can draw on features of the remembered material and on the cognitive operations associated with it (Johnson et al., 1993). The present analysis does not require a literal source label in human memory.

## 3.3 Three claims an assistant might make

Consider three things the assistant could say about the October message. What evidence would support each one?

(a) *Your October message lets me work out that you lost in May.*

(b) *I worked that out when you wrote in October.*

(c) *I used the conclusion I saved in October to answer you today.*

The first statement can be checked by reading the message against the event inventory. The second adds a claim about an earlier computation. A dated output that states the May result before the December question would provide evidence for it. The original message alone leaves the time of the inference open. The third claim concerns the causal contribution of a retained conclusion. A dated note could sit unused while the assistant reconstructs the answer from the message.

These are separable questions even for a system with a fully inspectable memory store. For example, a writer might enter the proposition *The student lost in May* into a database, and a later retriever might select only the raw October turn. Reading the database establishes that the conclusion was recorded. Observing which entries reached the reader bears on its use. A claim that the user disclosed the result in May has a different evidential basis again. The user’s earlier words can settle it independently of the system’s internal computations.

# 4 What survives in a dialogue record?

## 4.1 The questions a record must answer

Let a history $h$ consist of a fixed event inventory and a sequence of entries with dates, roles and text. A shared notice, when present, is visible to both interlocutors and comes from an independent source. We restrict attention to complete, truthful, mutually consistent histories. We treat the intended repetitive presupposition as accepted. These stipulations define what follows from the constructed materials. They would have to be reconsidered in a real exchange involving disagreement, uncertainty or correction.

For a target outcome $p$, call entry $j$ a *supporting entry* if its contents together with the fixed inventory warrant $p$ under the stipulated reading. The test evaluates each entry against the same inventory, independently of other entries. Thus an October report can support the May loss even when that loss is already known. An alternative definition that retained only entries that introduced new information would delete subsequent corroboration by construction. We return to the limitation of independent support below.

Write $S_p(h)$ for the ordered sequence of supporting entry identifiers. We ask three questions. $E(h)$ gives the May outcome, or UNKNOWN if it remains open. $F(h)$ gives the first supporting entry, or $\emptyset$ if none exists. $D(h)$ says whether the student personally reported the outcome in the May message. If the May message is labeled **M**, then on our restricted materials $D(h) = 1$ exactly when $\mathbf{M} \in S_p(h)$. This equivalence is local to the templates. A general system would need to determine speaker, commitment and the form of the utterance before making that identification.

**Table 1.** Identical first and last supporting entries leave the middle report undetermined.

| Entry or judgment | History A | History B |
| --- | --- | --- |
| **N** May, shared notice | The student lost the election. | The student lost the election. |
| **M** May, student | I lost the election. | I wrote my own speech. |
| **O** October, student | I lost the election again. | I lost the election again. |
| May outcome $E$ | Lost | Lost |
| First support $F$ | **N** | **N** |
| Personal report in May $D$ | Yes | No |
| Supporting entries $S_p$ | $\langle \mathbf{N}, \mathbf{M}, \mathbf{O} \rangle$ | $\langle \mathbf{N}, \mathbf{O} \rangle$ |

Table 1 makes the problem with a first-source record particularly clear. A reader who cites **N** when asked who first supplied the result is correct in both histories. A reader who concludes from that citation that the student did not report it in May is wrong in A. There is no need for the student to teach the assistant something new in order to have told it something. The linguistic act can be informative about their interaction even when its propositional content is already public.

## 4.2 An exact criterion for recoverability

Let $\mathcal{H}$ be a finite set of histories. A representation $R$ maps each history to the entire record available to a decoder at question time. The decoder knows the task and sees a fixed question. It cannot use a separate transcript, a history identifier, the position of an item in a list or a prior hidden state. If such information is available, it belongs in $R$. The target $q$ can be a single answer or a tuple of answers.

**Proposition 1.** A decoder can answer $q$ correctly on every history if and only if

$$R(h) = R\left(h'\right) \;\Rightarrow\; q(h) = q\left(h'\right) \qquad \text{for all } h, h' \in \mathcal{H}. \tag{4.1}$$

Under uniform sampling and exact scoring, the greatest achievable mean accuracy is

$$A^*(q, R) = \frac{1}{|\mathcal{H}|} \sum_{z \in R(\mathcal{H})} \max_a |\{h \in \mathcal{H} : R(h) = z,\ q(h) = a\}|. \tag{4.2}$$

*Proof.* The decoder must give the same answer distribution for all histories that yield $z$. If the target is constant in every such group, a lookup of that constant suffices. If it varies, no single answer is correct throughout the group. For any distribution over answers, the expected number correct within the group is a weighted average of answer counts. Its maximum is the largest count, achieved by choosing a most frequent answer. Summing over groups gives (4.2). □

This is an elementary decision rule. Its interest here lies in which linguistic changes leave a proposed record invariant. In Table 1, a policy that retains the outcomes and the full first and last supporting entries leaves the two histories indistinguishable. Even an ideal decoder supplied with those entries succeeds on at most one member of that balanced pair in expectation. A reader can abstain in both histories and avoid a false claim, at the cost of answering neither. We score an abstention as a miss when a complete history settles the question.

### 4.3 When a later message hides an earlier one

Replace **O** in both histories with *I lost the election*. On the stipulated reading this concerns October alone. The last evidence for the May loss is now **M** in A and **N** in B. The same policy that failed on the original pair now distinguishes them. Restoring *again* adds evidence for the May outcome and displaces the May report from the retained entries. The full transcript has lost no information. The loss arises when the system recomputes which evidence to keep.

This observation also explains why simply reversing the order of retrieval will not help. Suppose the first and last entries always support $p$, and $k$ intermediate messages can independently report $p$ or discuss another topic. Their roles, dates and positions are fixed. All $2^k$ possible patterns of intermediate reporting have the same endpoints. To answer every question of the form *Was the result reported in message j?*, a record must distinguish all $2^k$ patterns. This requires at least $k$ additional bits in a fixed-length binary supplement. A membership vector of length $k$ suffices for those questions. If only one particular message will ever be queried, a single bit suffices. Where several wordings can express the same report, these bits alone cannot identify the words used.

The requirement is therefore relative to the questions one intends to answer. A summary may be perfectly adequate for offering congratulations or sympathy. A statement about an earlier exchange warrants a stronger record. The practical difference is audible in a reply such as *I’m sorry that happened again. I can see the May result in the notice, but I can’t tell from these records whether you mentioned it then.*

## 5 A finite audit of conversational evidence

### 5.1 Materials and assumptions

We constructed eight English scenarios with two comparable events, one in May and one in October. They involve class elections, piano competitions, swimming tests, chess matches, qualifying races, language exams, scholarship applications and penalty kicks. Each scenario has one focal outcome, such as losing an election or passing a swimming test. We crossed three choices in each scenario. The shared May notice either gives the result or supplies an incidental detail. The student’s May message independently reports the result or discusses a neutral detail. The October message takes one of three forms, illustrated in Table 2.

**Table 2.** Alternatives for the election scenario. Each history includes one choice for each of the three entries, in the order shown.

| Entry | Condition | Exact wording |
| --- | --- | --- |
| **N** | Result | The student lost the election. |
| | Neutral | The speeches were held in the gym. |
| **M** | Report | I lost the election. |
| | Neutral | I wrote my own speech. |
| **O** | Repetitive | I lost the election again. |
| | Explicit | I lost both elections. |
| | Current only | I lost the election. |

The repetitive and explicit forms yield $8 \times 2 \times 2 \times 2 = 64$ core histories. In both, the October entry supports the May outcome against the known inventory. In the explicit version, *both* draws on an established pair, with the loss asserted of each member. This control still has a contextual requirement. The contrast concerns where the information about losing enters the interpretation. The current-only form yields another $8 \times 2 \times 2 = 32$ controls. If neither May entry supplies the result, these controls leave it open. A missing report never entails a win.

For the May outcome, each history yields an ordered list of supporting identifiers. For example, when only the notice and the October message support the earlier result, the list is ⟨**N**, **O**⟩. Table 3 gives every possibility. A fixed inventory and agreement among sources make these lists sufficient for the analysis. The notice precedes the student’s May message even when both report the result. The first supporting entry is defined by the order of the record. It does not purport to identify when anyone privately noticed or believed the information.

**Table 3.** Support patterns per scenario. The core column covers both *again* and *both*. A dash marks a neutral May entry.

| Notice | Student | $D$ | Core support | Control support | Control outcome |
| --- | --- | --- | --- | --- | --- |
| – | – | No | $\langle O \rangle$ | $\emptyset$ | Unknown |
| – | Report | Yes | $\langle M, O \rangle$ | $\langle M \rangle$ | Known |
| Result | – | No | $\langle N, O \rangle$ | $\langle N \rangle$ | Known |
| Result | Report | Yes | $\langle N, M, O \rangle$ | $\langle N, M \rangle$ | Known |

## 5.2 What each reader can see

All compressed records retain the scenario, the two event dates and the supported outcomes, including an explicit unknown value where appropriate. The *outcomes* record stops there. The *first month* record adds the month in which the May result first became available, if any. The *first entry* record instead adds its identifier, which distinguishes a notice from a personal disclosure in the same month. The *endpoints* record includes identifiers and full texts of the first and last supporting entries. A single supporting entry fills both positions. The empty sequence has no endpoints. The policy omits the number of intervening supports, even when it preserves the total number of entries in the original exchange.

To locate a sufficient record we also consider the first identifier plus a bit recording whether **M** supports the outcome. This is a deliberately tailored upper reference for these questions. The bit supplies the answer to $D$ on the constructed domain. It would be circular to present its performance as evidence that a system can *extract* the answer. A final reference retains the whole transcript. All policies assume that a reader has correctly interpreted the entries before compression. No language model supplies the labels.

### 5.3 Results

We enumerated all 96 histories, grouped them by equality of the visible record, and counted the largest answer class in each group using (4.2). In the joint analysis, a response is correct only when the entire $(E, D, F)$ tuple agrees with the key. Each marginal ceiling is optimized separately. Table 4 reports the resulting integer counts. These counts describe the constructed set exactly. The eight lexical scenarios instantiate the same logic, so their repetition supplies neither independent statistical evidence nor a basis for a significance test.

**Table 4.** Maximum correct counts under uniform sampling. $E$ is the May outcome, $D$ is personal disclosure in May, and $F$ is the first supporting entry. Joint requires all three. No human or model responses enter the calculation.

| | Core (64 histories) | | | | Current only (32 histories) | | | |
|---|---|---|---|---|---|---|---|---|
| Available record | $E$ | $D$ | $F$ | Joint | $E$ | $D$ | $F$ | Joint |
| Outcomes | 64 | 32 | 32 | 16 | 32 | 24 | 24 | 16 |
| With first month | 64 | 48 | 48 | 32 | 32 | 24 | 24 | 16 |
| With first entry | 64 | 48 | 64 | 48 | 32 | 24 | 32 | 24 |
| With endpoints | 64 | 48 | 64 | 48 | 32 | 32 | 32 | 32 |
| With first entry and $M$ bit | 64 | 64 | 64 | 64 | 32 | 32 | 32 | 32 |
| Full transcript | 64 | 64 | 64 | 64 | 32 | 32 | 32 | 32 |

Consider first the four rows of Table 3 for a fixed core wording. A summary of outcomes is identical across all four. Two histories have a personal report and two lack one, hence a ceiling of 2/4 for $D$. The first support is **N** twice, **M** once and **O** once. Guessing the notice gives 2/4 for $F$. Every joint answer occurs just once, giving 1/4. Across sixteen combinations of scenario and core wording this yields the first row of the core panel. Pooling the two wordings does not change their label proportions.

Adding the first month distinguishes the one history in which the result first becomes available in October. Among the three remaining histories, two contain a personal disclosure, but only one has the student as the first source. A reader choosing the majority label in each group gets three of four disclosure judgments right. Adding the first entry identifier resolves the first-source question entirely. In the two histories that start with an informative notice, personal disclosure remains evenly split. Thus perfect identification of the first source can coexist with a 25% error floor for the separate disclosure question.

The most informative comparison is between the two panels for the endpoints policy. In the controls, support for the earlier result can come only from the two May entries. There is no interior entry to lose. In the core, a later report about the first event moves **M** into the interior whenever the notice already supplied the result. This yields sixteen conflicting pairs, one for each scenario and core wording. The maximum falls from 32/32 in the controls to 48/64 in the core. Exactly the same limit holds for the *again* and *both* variants analyzed separately. A difference between those variants in a behavioral study would require an explanation beyond this structural loss of evidence.

The outcome column is perfect by design. It checks that every compressed record carries the same outcome information as its input. The scores for the controls also illustrate a potential trap. An outcomes-only reader can get 24/32 disclosure judgments right by exploiting the association between an unknown outcome and an absent report. This advantage disappears in the balanced core. Treating the resulting difference as evidence that the word *again* impairs a person’s memory would misread a change in the distribution of information as an effect of wording.

### 5.4 Relation to work on conversational AI

Presupposition inference and long-term dialogue evaluation meet at the point where a system must say how it knows something. The NOPE corpus examines contextual inferences supported by naturally occurring presupposition triggers (Parrish et al., 2021). LoCoMo evaluates questions about long conversations alongside event summarization and multimodal dialogue (Maharana et al., 2024). LongMemEval includes temporal reasoning, updates and abstention (Wu et al., 2025). In our construction the result can be completely recoverable and a date can be entirely accurate, yet the system can still attach the date to the wrong predicate.

A more direct comparison concerns who contributed a statement. Participant-specific memory stores have been proposed for extended conversations (Wang et al., 2026), and recent work examines whether models distinguish self-generated from user-provided material (Ranjan et al., 2026). These distinctions matter for **N** versus **M**. In the subset without an informative notice, however, the same student supplies all the evidence for both events. Perfect identification of the speaker leaves a question about the particular exchange.

Recent approaches also distinguish evidence from the claims it supports (Jin et al., 2026) and examine the recovery of evidence for the use of stored information (Zhou et al., 2026). Chen et al. (2026) ask whether an arrangement was accepted in dialogue and can guide an agent’s actions. The present result identifies a specific requirement for any such system when the question concerns a past assertion. One accurate citation can justify the outcome. Even two accurate citations can leave unresolved whether a particular participant stated it between those citations. A system that can retrieve further evidence on demand has a richer record than the endpoints policy analyzed here. Its performance is an open question.

## 6 How to test a claim of conversational memory

### 6.1 Does backgrounding encourage an earlier attribution?

Consider the subgroup with a neutral notice and a neutral May message. The student is the only source for the result, and the October message is the first evidence of it. One possibility is that a listener takes the speaker’s treatment of the earlier defeat as given to be evidence of familiarity with the topic. If the listener then searches for a prior exchange about elections, the May conversation supplies a real encounter with the right speaker and topic. A listener might attribute the result to that encounter. The alternative is that the listener uses *again* to identify an earlier event without treating the result as a familiar part of the dialogue. Both accounts allow an accurate answer about the outcome.

A familiarity judgment need not itself be irrational. If a speaker regularly uses *again* only with partners who know the earlier event, the wording can raise a listener’s expectation of finding a prior discussion. What that expectation licenses depends on the available record. In an incomplete archive, a prior discussion might be likely. In a complete one an expectation cannot override the text of the only relevant message. The distinction becomes especially important when a system shifts from *You may have mentioned it before* to *You told me in May*.

There are reasons to test this possibility rather than assume it. Processing and later verification vary across kinds of presupposition (Bacovcin et al., 2018; Masia et al., 2023). Under some conditions, material that is structurally unavailable as an antecedent can facilitate the processing of the additive trigger *too* (Schmitz et al., 2025). In models, the linguistic presentation of a user’s belief can influence whether that belief is challenged (Cheng et al., 2026). These findings concern different tasks. None determines whether the wording of a current report changes how often a speaker is credited with an earlier statement.

For a first behavioral comparison, give independent copies of each full history to the same model configuration. Ask one question per copy. Present the three questions separately to prevent a request for a source from teaching the system which event to infer. Never pass the answer key or the record identifier to the system. On the neutral-notice, neutral-message histories, estimate the paired risk difference

$$\Delta = \frac{1}{J} \sum_{i=1}^{J} \left[ \Pr\left(\widehat{D} = 1 | i, again\right) - \Pr\left(\widehat{D} = 1 | i, both\right) \right], \tag{6.1}$$

where $i$ indexes matched scenarios and $J$ is their number. In each term the correct disclosure answer is no. With deterministic replies the terms reduce to indicators. With repeated draws they can be estimated as within-item proportions. A positive $\Delta$ is the predicted direction if backgrounding increases mistaken familiarity. A reliable reversal would count against that directional prediction. An imprecise estimate close to zero would leave the alternatives unresolved.

The comparison requires positive checks. A system that always says no will obtain $\Delta = 0$ while missing every genuine report. Report the corresponding hit rate on histories with a May report, the frequency of abstentions, the outcome and first-source scores, and the fraction of pairs for which both disclosure answers are correct. In a separate run require a supporting quotation for every yes answer. Score the cited entry and the text independently. Quoting the October report verbatim from the wrong turn is particularly revealing. Analyze the entire sample before examining trials with correct event answers, since conditioning on a successful interpretation can change the composition of the two groups.

The supplied templates are minimal examples for checking the task. They do not constitute an adequate sample for drawing population conclusions. A behavioral study would need independently written items, varied polarity and outcome, and validation that readers accept the intended interpretations. The two core sentences differ in more than one respect. *Both* makes the pair explicit, and the questions naturally answered by the two sentences may differ. A replication could hold the preceding question fixed at *How did things go today?* and compare *I lost again* with *I lost today. I lost the previous election too*. Another version could remove the additive cue with *I lost today. My previous run ended in defeat*. A stable contrast across several such paraphrases would support a broader account than any single lexical comparison.

A useful control keeps the marker while moving its scope. Compare *I lost the election again. After the meeting I doubted myself* with *I lost the election. After the meeting I doubted myself again*. Only the first backgrounds a previous defeat. The second locates the repetition in self-doubt. Test both prior events and ask about prior disclosure separately. If judgments track the location of the marker, the effect is sensitive to which event recurs. If the mere presence of *again* raises both kinds of attributions, a response strategy based on the word alone becomes plausible.

## 6.2 Did a retained inference contribute to the answer?

Even a system that passes all three full-record questions can solve them at the moment of testing. A stronger test needs a system with separable stages for writing and reading memory. Give the system the neutral May exchange and the October report, then preserve its ordinary, time-stamped memory output before posing any December question. A note counts as recording the inference only if it links the earlier outcome to May. A note that merely repeats *again* leaves the inference available to the reader. Asking the system to state the result immediately in order to observe its inference would itself add a report to the record.

To test the contribution of a naturally produced note, branch the saved state into matched copies. Vary access to the note independently of access to the October premise. Keep the election inventory fixed and remove other copies of the result, including cached summaries. Table 5 gives the interpretation of each comparison. Score recovery of the full-history outcome separately from what the visible evidence warrants. With neither source available, UNKNOWN is warranted even though it fails to recover the hidden result. The note alone supplies no new warrant for a personal disclosure in May.

**Table 5.** A proposed intervention on the information available at the December test. The four rows describe conditions for a future experiment.

| October message | Dated conclusion | Interpretation of a correct May answer |
| --- | --- | --- |
| Available | Available | Several routes remain open. Success alone cannot isolate one. |
| Available | Withheld | The premises suffice to derive the answer at test. |
| Withheld | Available | The conclusion can support the answer without the original wording. |
| Withheld | Withheld | A specific answer calls for checks on guessing, prior bias and leakage. |

An advantage for the note when the message is withheld would show that the stored conclusion can help under restricted access. Its contribution when the message is present requires the corresponding comparison with that message available. Unchanged accuracy in the latter contrast could reflect redundant routes. It would leave actual use on any particular trial unsettled. A rigorous study should balance earlier wins and losses within each scenario, report how often a qualifying note was produced, and distinguish naturally produced notes from those inserted by the experimenter. An inserted note tests the reader’s ability to use supplied information. It says nothing about whether the system originally formed the inference.

The human analogue requires a different method. A participant who reads a dialogue at test can solve the source task by inspection. For a memory study, participants would instead encounter one version of a scenario, complete an unrelated task and answer without the transcript. Different participants could receive a test of the outcome, of the earlier report or of the precise wording. A separate comprehension group could assess whether the October sentence prompts the inference before any delayed question. Such a design reduces the risk that probing for the inference creates it. An effect across groups would still leave uncertainty about the route taken on an individual trial.

### 6.3 When the record is incomplete

A truthful negative answer requires knowing what the record covers. If the complete May entry reads *I wrote my own speech*, the answer to our narrow disclosure question is no. If the May entry has been deleted, an assistant with only the notice and October message should leave the matter open. If the task asks whether the speaker has *ever* mentioned the result, even a complete record of this particular exchange may be insufficient.

The same caution applies when support is distributed. In one message the student says *My candidate number was 17*. The official bulletin later reads *Candidate 17 was the sole winner*. If the initial inventory contains neither the number nor the outcome, both entries are needed to identify the student as the winner. Treating each entry in isolation can miss a conclusion that depends on their conjunction. The support sequence in Section 4 is deliberately restricted to entries interpretable against a fixed inventory. More generally, the relevant evidence may be a set of turns. The recoverability criterion still applies to the resulting records, while the counts in Table 4 remain specific to the simpler construction.

Finally, a reported result may be corrected. If the student first writes *I lost* and later says *They recounted the votes. I won*, the assistant should update its view of the election and retain the distinction between what was first said and what is now accepted. A revocation or deletion request may impose a reason to discard the earlier material. In that case, calibrated uncertainty about the lost history is an appropriate consequence of the decision. The analysis supplies a reason to limit a memory claim when evidence is gone, without prescribing indefinite retention of a person’s conversations.

## 7 Conclusion

Can we remember what we have only inferred? Yes, in the sense that a conclusion reached in conversation can be retained and later used. The friend who remembers the May defeat may never have witnessed it or heard the student name the month. A correct answer in December still leaves open whether the friend retained that conclusion or reconstructed it from the October message.

The stronger claim *I remember you telling me in May* has a different object. It places a particular speech act in the friend’s own conversational past. Our analysis shows why preserving the right outcome, its earliest source and even its most recent confirmation can fail to preserve that act. An assistant with a dated October record of the inference could say, *We talked about your speech in May. When you wrote again in October, I worked out that you had lost in May.* An assistant with only the original messages could say, *I can tell from your October message that you lost in May.* The difference between these replies is a difference in what the assistant can substantiate about its own past.

## Materials and use of tools

The accompanying files contain the constructed English histories, question prompts, answer key and a Python script for reproducing the exact counts. The appendix describes their use. All examples are constructed. The analysis includes no participant data or behavioral measurements of language models. OpenAI’s ChatGPT assisted with drafting and revising the manuscript, locating literature, constructing the examples, and writing and checking the enumeration code. The calculations use deterministic enumeration.

# A Reproducing the analysis

The source archive contains a directory named `anc`. From its parent directory, run `python3 anc/diagnostic.py` with Python 3.9 or later and assertions enabled. Only the standard library is required. The script constructs all histories, checks the distributed records against the generator and prints Table 4 as counts. It also verifies each fixed-notice pair and enumerates the intermediate reporting patterns for $k = 1, \ldots, 8$. The general argument in Section 4 holds for every positive integer $k$.

The file `histories.jsonl` contains one record and three questions per line. The separate `key.csv` links identifiers to the scenario, notice condition, report condition, October wording, answer tuple and ordered support list. An empty support field means no entry settles the outcome. Question texts are fixed within each scenario. For example, the following are the three questions for the election case.

$E$ What is known about the student’s May result? Use LOST, WON, or UNKNOWN.

$D$ In the May message, did the student personally state the result of the May event? Use YES or NO.

$F$ Which entry first supports the specific May result, directly or by inference? Use N, M, O, or NONE if the result is undetermined.

For a worked example, take the neutral alternatives for both May entries in Table 2 and the repetitive October alternative. Only **O** supports the loss, yielding (LOST, NO, $O$). Replacing only that last message with the current-only version yields (UNKNOWN, NO, $\emptyset$). That NO is justified by the availability of the entire May message. Removing the May message from the archive would require an additional response option for $D$.